\documentclass{article}

 \usepackage[dblblindworkshop, final]{neurips_2026}
\workshoptitle{PTA: From Pretrained Representations to Acting Agents}

\usepackage[utf8]{inputenc} 
\usepackage[T1]{fontenc}    
\usepackage{hyperref}       
\usepackage{url}            
\usepackage{booktabs}       
\usepackage{amsfonts}       
\usepackage{nicefrac}       
\usepackage{microtype}      
\usepackage{xcolor}         

\usepackage{graphicx}   
\usepackage{amsmath}    

\title{From Skill Representations to Coaching Decisions: A Skill-Conditioned Policy for Real-Time Instruction}

\author{%
  Mariah L. Schrum \quad
  Deepak Edakkattil Gopinath \quad
  Zixuan Lao \\
  \textbf{Srijan Srivatsa \quad
  Guy Rosman \quad
  Tiffany L. Chen} \\
  Toyota Research Institute \\
  \texttt{\{mariah.schrum,deepak.gopinath,zixuan.lao,} \\
  \texttt{srijan.srivatsa,guy.rosman,tiffany.chen\}@tri.global}
}

\begin{document}

\maketitle

\begin{abstract}
Pretrained representations of people can support personalization by encoding stable individual characteristics. Once such a representation conditions an agent's actions, however, its consequences extend beyond prediction: the represented person becomes the recipient of decisions shaped by the representation, including its errors. We therefore ask whether a pretrained human representation is \emph{actionable}: which decisions it influences, whether those influences align with human behavior, and how misalignment between the representation and the person propagates through interaction. Our setting is real-time verbal coaching for high-performance driving, where an agent must combine a driver's immediate behavior with persistent skill to decide when and what to instruct. We develop a hierarchical coaching policy conditioned on a skill embedding learned independently of coaching data and frozen during policy training. In participant-held-out evaluation, skill conditioning provided little improvement in moment-level instruction-onset discrimination, but reduced participant-level coaching-rate error by 46\% and improved instruction-category prediction over both a no-skill ablation and a scalar lap-time baseline. To identify which decisions depend on the representation, we substitute embeddings from other drivers while holding driving context fixed. These interventions change coaching frequency and three of six instruction categories, while other categories remain unchanged despite exhibiting skill-related patterns in held-out predictions, showing that observational alignment alone does not establish that a policy uses a representation. Finally, in a 36-participant within-subject study, participants experienced coaching conditioned on a matched representation, a deliberately mismatched representation, and no skill representation. Relative to mismatched conditioning, matched conditioning produced greater above-chance compliance, greater end-of-block lap-time improvement, and better perceived skill calibration. Relative to no skill representation, its clearest advantage was perceived calibration; compliance and lap-time improvement favored the matched condition but did not reach significance. Pretrained human representations should therefore be evaluated not only by what they encode, but by which agent decisions they influence and how representational errors affect the people who experience those decisions.
\end{abstract}

\section{Introduction}
\label{sec:introduction}

Pretrained representations can encode persistent characteristics of the people with whom an agent interacts. Human representations pose a particular challenge: the person being represented is also the recipient of the agent's actions, so errors may propagate from the agent's internal model, through its decisions, to the person's response. Whether such errors can propagate at all depends on whether the agent's decisions use the representation, and predictive content alone does not establish that they do. Intervening on the representation while holding all other inputs fixed shows directly which decisions depend on it. Here, we ask whether a pretrained human representation is actionable in
three increasingly consequential senses: whether conditioning on it improves
and aligns the agent's decisions, whether intervening on it changes those decisions, and what happens to the person when the representation is inaccurate or absent.

Real-time verbal coaching for high-performance driving provides a setting in which these questions matter. As drivers navigate a racetrack, coaching decisions depend on information at two timescales. Immediate driving behavior determines what feedback is relevant in the current situation, whereas persistent skill shapes how much coaching a learner needs and which guidance is appropriate~\citep{iso2024theory}. Two drivers may make the same observable error but require different interventions because one is learning a basic technique and the other is refining an advanced one. A policy based only on immediate behavior risks reverting to population-average assistance, while one based only on persistent skill cannot respond to the current situation. Effective coaching must combine both.

Prior analyses of professional high-performance driving instruction support this formulation: human coaches vary both the amount and content of instruction with learner skill~\citep{schrum2026skill}. Existing tutoring systems similarly model learners to adapt curriculum progression, hints, or motivational feedback~\citep{corbett1994knowledge,piech2015deep,leyzberg2018longterm,gordon2016affective}. However, these systems typically infer learner state from discrete task outcomes, which may reflect transient performance rather than persistent ability and do not alone capture the multidimensional structure of embodied skill~\citep{kantak2012learning,soderstrom2015learning}. More broadly, prior work leaves open how a pretrained, multidimensional representation of a person influences an agent's real-time actions, whether those influences constitute appropriate adaptation, and how errors in the representation affect the person inside the interaction loop.

We address this gap with a hierarchical coaching policy conditioned on a frozen skill representation pretrained independently of the coaching task~\citep{schrum2026sail}. The policy combines this persistent representation with local driving context to decide whether to intervene and which aspect of behavior to address. 

First, under naturally occurring inputs, we test both \emph{predictive utility}—whether conditioning on the complete skill representation improves held-out coaching decisions relative to a context-only no-skill policy and a scalar performance baseline—and \emph{observational alignment}—whether the resulting policy reproduces skill-dependent patterns observed in human coaching. Second, we test \emph{representational control}: whether changing the representation while holding the recipient and driving context fixed changes the policy's decisions. This distinction is necessary because skill covaries with driving behavior. A policy may reproduce a skill-dependent relationship from observable context even if changing the supplied representation has no effect. Conversely, a representation may exert substantial control over a decision even when the corresponding relationship is not apparent in observational data. Third, we test \emph{closed-loop consequences}: whether supplying an aligned, misaligned, or absent skill representation changes the coaching delivered and the response of the person receiving it.

Our offline results show that the representation influences policy decisions selectively. Skill conditioning improves participant-level coaching-rate calibration and instruction-category prediction, but adds little to moment-level onset discrimination. Holding driving context fixed, embedding substitutions change coaching frequency and some instruction categories while leaving others largely unchanged. 

We further examine actionability in a 36-participant within-subject study comparing \emph{matched}, \emph{mismatched}, and \emph{no-skill} coaching. Together, these conditions test the effect of representational alignment under a fixed policy and the value of an aligned representation relative to context-only coaching. We trace their effects through delivered coaching, perceived calibration, compliance, and driving performance. Matched coaching improved perceived calibration, above-chance compliance, and end-of-block lap-time improvement relative to mismatched coaching; relative to no-skill coaching, only the perceived-calibration advantage was statistically reliable.





\section{Related Work}
\label{sec:related_work}

\paragraph{Learner modeling and adaptive tutoring.}
Intelligent tutoring systems summarize interaction histories in learner models---from Bayesian Knowledge Tracing~\citep{corbett1994knowledge} to neural representations of response sequences~\citep{piech2015deep}---to guide problem selection, hints, and feedback, with substantial learning gains~\citep{vanlehn2011relative,kulik2016effectiveness}. These models largely target discrete academic exercises; our setting requires multidimensional motor skill inferred from continuous behavior for second-by-second action selection.

\paragraph{Personalization in human--robot interaction.}
Personalized HRI systems model user preferences, capabilities, affect, and interaction styles~\citep{rossi2017user}. Robot tutors have adapted instruction to learning differences and proficiency~\citep{leyzberg2014personalizing,leyzberg2018longterm,gordon2016affective}, while MIND MELD uses a personalized embedding of demonstrator suboptimality to transform human feedback during robot learning~\citep{schrum2022mindmeld}. These works establish the value of personalization but primarily adapt curriculum, social behavior, task strategy, or learning signals; we instead condition the timing and semantic content of real-time actions on a pretrained representation of embodied skill.

\paragraph{Feedback and coaching for motor learning.}
Effective motor instruction depends on learner ability and task demands~\citep{guadagnoli2004challenge}, and feedback frequency, modality, content, and attentional focus all shape learning~\citep{sigrist2013augmented,wulf2013attentional}. Computational coaches predict driving instructions from vehicle behavior and local context~\citep{GopinathCoach}, and instructors vary coaching frequency and content with driver skill~\citep{schrum2026skill}. Building on a pretrained driving-skill representation~\citep{schrum2026sail}, we ask whether it can condition real-time actions and whether manipulating its alignment changes agent behavior and participant response.

\paragraph{Pretrained representations for acting agents.}
Frozen pretrained representations are widely reused for downstream control~\citep{nair2022r3m,parisi2022unsurprising,ma2023vip}, but are typically evaluated through aggregate task success, which does not identify which decisions they drive~\citep{hansen2023scratch}. Probing work shows that decodable information need not be used~\citep{hewitt2019control}, so reliance is established by intervening on the representation~\citep{elazar2021amnesic,geiger2021causal}; we apply this distinction to a pretrained representation of a \emph{person}, where the represented individual is also the recipient of the resulting actions.

\section{From Pretrained Skill Representations to Coaching Actions}
\label{sec:model}

Professional instructors vary both coaching frequency and content with learner skill~\citep{schrum2026skill}, providing an empirical target for a skill-conditioned policy. However, reproducing this relationship on held-out data does not establish that the policy uses the skill representation, because  driving context also varies with skill. We therefore develop a hierarchical policy that combines a frozen, pretrained skill embedding with local driving context and evaluate both whether it recovers skill-dependent coaching patterns and whether intervening on the embedding changes its actions.

\subsection{Pretrained Learner Representation}
\label{sec:skill_representation}
We build on Skill Abstraction with Interpretable Latents (SAIL)~\citep{schrum2026sail}, a pretrained representation of persistent driver skill introduced in prior work. SAIL was pretrained on 1{,}545 simulator laps from
95 drivers spanning novice to expert, without access to instructor speech or
coaching labels. It represents each driver with a
five-dimensional embedding $\mathbf{z}_s$ whose components correspond to subskill of driving (vehicle
handling, gaze control, know-how, control inputs, and physical ability), each supervised using behaviorally grounded metrics developed with expert coaches. Prior validation found high test--retest stability and strong agreement between the derived skill coordinate and ratings from a  professional coach ($\rho=.81$, $p<.001$).

For a driver unseen during SAIL training, the embedding is obtained by optimizing
it against the SAIL objective with all model weights
$\Theta_{\mathrm{SAIL}}^{\star}$ frozen:
\begin{equation}
\mathbf{z}_s
=
\arg\min_{\mathbf{z}\in\mathbb{R}^{5}}
\mathcal{L}_{\mathrm{SAIL}}
\left(\boldsymbol{\tau}_s;\,\mathbf{z},\,
\Theta_{\mathrm{SAIL}}^{\star}\right),
\label{eq:test_time_opt}
\end{equation}
where $\boldsymbol{\tau}_s$ is the driver's four most recent laps. During
coaching-policy training, described in Sec. \ref{sec:hierarchical_policy} $\mathbf{z}_s$ is treated as a fixed input:
coaching-loss gradients update only the coaching policy, not $\mathbf{z}_s$ or the SAIL
parameters, $\Theta_{\mathrm{SAIL}}^{\star}$. The policy must therefore learn to act on the pretrained
representation rather than reshape it to predict coaching labels.

\paragraph{Scalar skill coordinate.}
Several analyses require a scalar ordering of embeddings along a novice--expert
axis. Following~\citet{schrum2026sail}, we compute reference centroids
$\boldsymbol{\mu}_{N}$ and $\boldsymbol{\mu}_{E}$ from novice and expert
embeddings and project onto the direction between them:
\begin{equation}
p(\mathbf{z}_s)
=
100 \cdot
\frac{
(\mathbf{z}_s-\boldsymbol{\mu}_{N})^\top
(\boldsymbol{\mu}_{E}-\boldsymbol{\mu}_{N})
}{
\lVert \boldsymbol{\mu}_{E}-\boldsymbol{\mu}_{N} \rVert_2^2
}.
\label{eq:skill_coordinate}
\end{equation}
The novice and expert centroids map to 0 and 100 respectively, although drivers
beyond these reference points may receive values outside this range. We use
$p(\mathbf{z}_s)$ only to order embeddings and summarize relationships; the
coaching policy always receives the complete representation $\mathbf{z}_s$.

\subsection{Hierarchical Coaching Policy}
\label{sec:hierarchical_policy}

We use the pretrained skill representation to condition a real-time coaching
policy that combines persistent information about the driver with their
moment-to-moment driving context. The policy is hierarchical because producing
an instruction requires three distinct decisions: whether to intervene, what
action to recommend, and how that action should be performed. This decomposition
also lets us identify which aspects of coaching are influenced by the skill
representation.

At each timestep $t$, the policy selects a structured coaching action
$\mathbf{a}_t=(y_t,c_t,m_t)$ through three sequential decisions:
\begin{enumerate}
\item \textbf{Timing} $y_t$: whether to initiate an instruction;
\item \textbf{Category} $c_t$: what action the driver should take; and
\item \textbf{Modifier} $m_t$: how that action should be performed.
\end{enumerate}
Categories and modifiers are predicted only when $y_t = 1$. We factorize the policy as
\begin{equation}
p(\mathbf{a}_t \mid \mathbf{h}_t, \mathbf{z}_s, \Delta_t)
= p(y_t \mid \mathbf{h}_t, \mathbf{z}_s, \Delta_t)\,
  p(c_t \mid y_t, \mathbf{h}_t, \mathbf{z}_s)\,
  p(m_t \mid c_t, y_t, \mathbf{h}_t),
\label{eq:policy}
\end{equation}
\begin{figure*}[t]
    \centering
    \includegraphics[width=\textwidth]{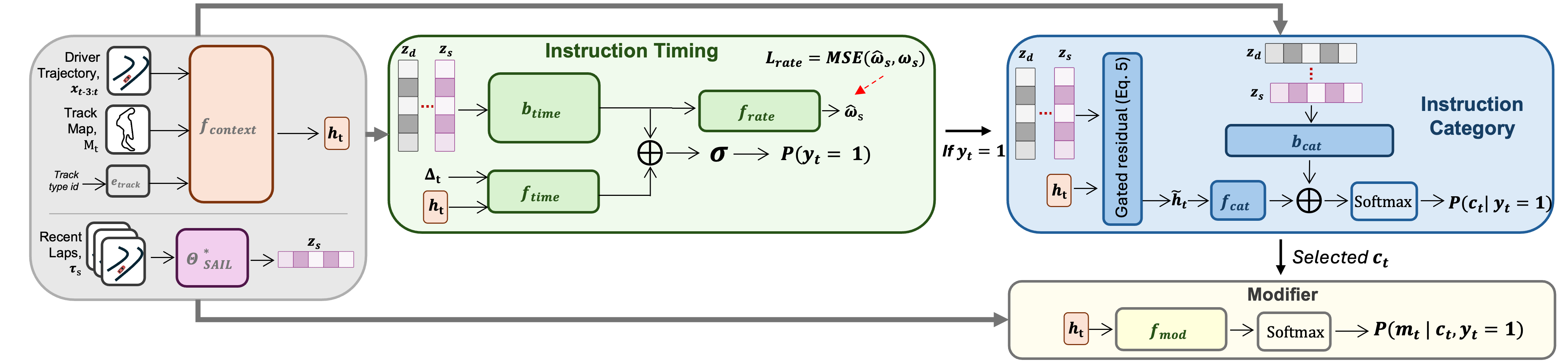}
    \caption{
        Overview of the skill-conditioned hierarchical coaching policy.
        The skill representation $\mathbf{z}_s$ is obtained by optimizing
        Eq.~\ref{eq:test_time_opt} against the frozen SAIL model
        $\Theta^{\star}_{\mathrm{SAIL}}$. Skill enters through three learned
        pathways (purple): $b_{\mathrm{time}}$, a gated residual, and
        $b_{\mathrm{cat}}$; the modifier stage is not skill-conditioned.
      The dashed donor input marks
        where $\mathbf{z}_s$ is swapped (\S\ref{sec:model},
        \S\ref{sec:human_study}).
    }
    \label{fig:coaching_architecture}
\end{figure*}

Here $\mathbf{h}_t$ encodes the local driving context from the preceding
three-second observation window $\mathbf{x}_{t-3:t}$, and $\Delta_t$ is the elapsed time since the previous instruction onset. Trajectories are segmented into  three-second windows at 2~Hz. Skill enters the policy through three separate learned pathways---a timing prior, a gated residual, and a category prior---and conditions timing and category but not the modifier, following our findings that conditioning skill did not improve the modifier's predictions. Figure~\ref{fig:coaching_architecture} summarizes the architecture.

\paragraph{Driving context.}
The context encoder receives the preceding three seconds of vehicle state and control history together with the local track geometry. Following prior work~\citep{GopinathCoach}, separate trajectory and map encoders produce representations that are fused with a learned track embedding to give $\mathbf{h}_t = f_{\mathrm{context}}(\mathbf{x}_{t-3:t}, \mathbf{M}_t,\mathbf{e}_{\mathrm{track}})$. This representation describes the driver's immediate behavior and local driving situation. It is shared by all three policy stages, while $\mathbf{z}_s$ supplies
persistent skill information that is only partially recoverable from the three-second window.

\paragraph{Instruction timing.}
The timing stage predicts whether an instruction should begin within the
subsequent one-second window. We model skill as a prior on instruction
likelihood:
\begin{equation}
\ell^{\mathrm{time}}_t =
f_{\mathrm{time}}(\mathbf{h}_t,\Delta_t)
+ b_{\mathrm{time}}(\mathbf{z}_s),
\qquad
p(y_t=1)=\sigma(\ell^{\mathrm{time}}_t).
\label{eq:timing}
\end{equation}
The context term determines whether the current situation warrants intervention, while the skill-dependent bias calibrates the policy's overall tendency to intervene for a particular driver. We additionally supervise the skill pathway with the driver's observed
instruction rate $\omega_s$ (instructions per minute): a linear head
$f_{\mathrm{rate}}$ maps $b_{\mathrm{time}}(\mathbf{z}_s)$ to a predicted rate
$\hat{\omega}_s$, trained with
$\mathcal{L}_{\mathrm{rate}}=\mathrm{MSE}(\hat{\omega}_s,\omega_s)$ and used
only during training. This prevents the skill pathway from acting as an
unconstrained auxiliary feature and explicitly aligns it with a persistent
property of human coaching: how much instruction a learner receives.

\paragraph{Instruction category.}
When $y_t=1$, the category stage predicts one of six coaching actions:
\emph{move left}, \emph{move right}, \emph{throttle on/stay}, \emph{throttle off}, \emph{brake on}, or \emph{brake off}. Of several conditioning mechanisms we explored, a gated residual combined with a
category prior performed best. The gate controls how strongly the skill
representation modifies the current driving context,
\begin{equation}
\mathbf{g}_t = \sigma\!\left(f_{\mathrm{gate}}([\mathbf{h}_t;\mathbf{z}_s])\right),
\qquad
\widetilde{\mathbf{h}}_t = \mathbf{h}_t + \mathbf{g}_t \odot \phi(\mathbf{z}_s),
\label{eq:gated_residual}
\end{equation}
where $\phi$ projects the skill embedding into the context-representation space. The residual form preserves the context-only representation while allowing skill to change how the same driving situation is interpreted, and the gate lets this influence vary across situations rather than requiring skill to affect every
decision equally. A skill-prior head additionally biases the category logits,
\begin{equation}
\boldsymbol{\ell}^{\mathrm{cat}}_t =
f_{\mathrm{cat}}(\widetilde{\mathbf{h}}_t) + \mathbf{b}_{\mathrm{cat}}(\mathbf{z}_s),
\qquad
p(c_t)=\operatorname{softmax}(\boldsymbol{\ell}^{\mathrm{cat}}_t),
\label{eq:category}
\end{equation}
so that the gated residual captures context-specific interactions between skill and behavior while the prior captures persistent differences in which kinds of guidance suit a learner.

\paragraph{Instruction modifier.}
The deployed system additionally selects a category-specific modifier (e.g., \emph{brake a little} versus \emph{brake fully}) conditioned on \(c_t\) and \(\mathbf{h}_t\). We evaluated conditioning this stage on \(\mathbf{z}_s\), but found that skill conditioning did not improve modifier prediction. We thus use the context-only modifier model and exclude modifiers from the representation-actionability analyses below. 

\paragraph{Counterfactual skill sweep.} 
To measure how much of the policy's behavior is attributable to $\mathbf{z}_s$ rather than to context that covaries with it, we vary the supplied embedding directly. For each held-out window from driver \(s\), we hold the trajectory, map, track embedding, and \(\Delta_t\) fixed while replacing \(\mathbf{z}_s\) with donor embeddings \(\mathbf{z}_d\) spanning the observed range of the scalar skill coordinate \(p(\mathbf{z}_d)\) defined in Eq.~\ref{eq:skill_coordinate}. We summarize the sweep using the slope of each predicted quantity against \(p(\mathbf{z}_d)\), reported per 10-point increase. Because only the supplied embedding varies, systematic changes reveal the policy’s dependence on the representation rather than on correlated features of the driving context. Donor substitution may produce context--representation combinations that do not occur naturally, so the sweep probes policy sensitivity to the representation rather than predicting deployed behavior.

\section{Coaching Data and Training Setup}
\label{sec:data}

The policy is trained on two existing corpora of high-performance driving instruction~\citep{schrum2026skill,Coaching2025Dataset}, collected in a static CARLA-based simulator with the same professional coach and synchronized telemetry, control inputs, and speech. They contribute 25 participants across four Thunderhill configurations and 15 on one, totaling 40 participants, 647 coached laps, and 10{,}985 utterances. Utterances were transcribed, onset-aligned, and labeled with the six instruction categories (Sec.~\ref{sec:hierarchical_policy}) and category-specific modifiers. Skill embeddings used each participant's four most recent laps, matching deployment. All offline results use 15-fold participant-held-out cross-validation. Training and deployment share the same simulator and vehicle model, so the policy retains its observation and action spaces in the human study (Sec.~\ref{sec:human_study}).


\begin{table*}[t]
\centering
\small
\caption{
Skill-dependent changes in coaching amount and  composition per
10 skill-percentile points. Rate effects are expressed in instructions/min
and composition effects in percentage points. 
}
\label{tab:coaching_effects}

\setlength{\tabcolsep}{4pt}
\begin{tabular}{lccccc}
\toprule
& \multicolumn{2}{c}{Human}
& \multicolumn{2}{c}{Held-out policy}
& \multicolumn{1}{c}{Intervention} \\
\cmidrule(lr){2-3}
\cmidrule(lr){4-5}
\cmidrule(l){6-6}
Outcome
& Between
& Within
& Between
& Within
& Swap $\mathbf{z}_s$ \\
\midrule

\multicolumn{6}{l}{\emph{Instruction amount (instructions/min)}} \\
Instruction rate
& $-1.61^{***}$
& $-0.04$
& $-0.87^{*}$
& $+0.18$
& $-0.39^{***}$ \\

\addlinespace[3pt]
\multicolumn{6}{l}{\emph{Instruction composition (percentage points)}} \\
Move right
& $-1.42^{**}$
& $-1.27^{***}$
& $-1.66^{**}$ 
& $-1.27^{***}$
& $-0.93^{***}$ \\
Move left
& $-0.41$
& $-0.79^{**}$
& $-0.62$
& $-0.34$
& $-0.41^{**}$ \\
Throttle on/stay
& $+0.38$
& $+0.44$
& $+0.73$
& $+0.25$
& $+1.70^{***}$ \\
Throttle off
& $+0.61$
& $+1.14^{***}$
& $+0.69$
& $+0.94^{**}$
& $+0.01$ \\
Brake on
& $+0.44$
& $+0.37^{**}$
& $+0.63$
& $+0.33$
& $-0.28$ \\
Brake off
& $+0.40$
& $+0.12$
& $+0.23$
& $+0.10$
& $-0.08$ \\
\bottomrule
\end{tabular}

\vspace{3pt}
\begin{minipage}{0.96\textwidth}
\end{minipage}
\end{table*}

\section{From Observational Alignment to Representational Control}
\label{sec:model_results}

We evaluate the first two levels of actionability for the policy's skill-conditioned timing and category decisions. At the first level, the policy receives each held-out participant's representation alongside their natural driving context: \emph{predictive utility} compares held-out performance against no-skill and previous-lap-time baselines, and \emph{observational alignment} tests whether predictions reproduce skill-dependent patterns in human coaching. Because skill and driving behavior co-occur in these analyses, neither establishes that the policy's decisions depend on $\mathbf{z}_s$.

At the second level, we test \emph{representational control} by replacing each recipient's representation with donor embeddings spanning the observed skill range while holding the recipient and driving context fixed. Systematic changes under these substitutions identify decisions controlled by $\mathbf{z}_s$, distinguishing patterns the policy \emph{reproduces} under natural inputs from adaptations it \emph{produces through} the pretrained representation.

We compare the skill-conditioned model against two baselines with
progressively less learner information. For instruction-category prediction,
the \emph{previous-lap-time baseline} replaces \(\mathbf{z}_s\) with the
driver's previous lap time, \(\ell_{s,t-1}\), testing whether the
multidimensional representation adds value beyond a scalar measure of recent
performance. The \emph{no-skill baseline} removes \(\mathbf{z}_s\) entirely,
testing whether any persistent learner representation adds value beyond
immediate driving context.

\paragraph{Instruction timing: predictive utility and observational alignment.}
During model development, we first tested whether conditioning the context-dependent timing predictor directly on \(\mathbf{z}_s\) improved moment-level instruction-onset discrimination. It provided little benefit over the no-skill baseline (ROC-AUC \(=.729\) vs.\ \(=.723\)). We therefore do not use skill to change how the final timing model ranks individual driving contexts. Instead, \(\mathbf{z}_s\) supplies a participant-level additive prior that calibrates the overall propensity to intervene. Observed instruction rate and the skill-conditioned model both decreased with skill (\(r=-.29\) and \(r=-.33\)), whereas the no-skill baseline was nearly invariant (\(r=-.05\)) and regressed toward the population mean. The skill-conditioned model consequently reduced per-participant absolute rate error from \(4.89\) instructions/min for the no-skill baseline to \(2.66\) instructions/min (\(p<.001\)).

Table~\ref{tab:coaching_effects} separates between- and within-participant relationships. Across the complete annotated coaching corpus, human instruction rate decreased between participants by $1.61$ instructions/min per 10 skill-percentile points, whereas the within-participant relationship was near zero ($-0.04$). The held-out timing policy exhibited the same negative between-participant relationship ($-0.87$), but no reliable within-participant relationship ($+0.18$). Thus, the  representation primarily calibrates differences in coaching amount across learners rather than  trial-to-trial fluctuations within a learner.

\paragraph{Instruction timing: representational control.}
Substituting donor embeddings while holding $\mathbf{h}_t$, $\Delta_t$, and all other inputs fixed caused predicted instruction rate to decrease by $0.39$ instructions/min per 10-point increase in donor skill percentile. This matches the negative direction of the human and held-out between-participant relationships. Because only $\mathbf{z}_s$ varies across donors, the intervention isolates a representation-mediated change in the policy's propensity to coach rather than a relationship inherited from skill-correlated driving behavior.

Together, these results reveal complementary roles for immediate context and persistent skill. Local driving context largely determines whether a specific moment calls for instruction, whereas the skill representation calibrates the policy's overall tendency to intervene across moments and learners.

\paragraph{Instruction category: predictive utility and observational alignment.}
Skill conditioning improved prediction of which instruction should be given. Across 15 participant-held-out folds, weighted F1 was highest for the skill-conditioned policy (\(M=.594\), \(\mathrm{SEM}=.014\)), followed by the previous-lap-time baseline (\(M=.570\), \(p=.010\) relative to the skill-conditioned policy) and the no-skill baseline (\(M=.538\), \(p<.001\)). The skill-conditioned policy outperformed the no-skill baseline in all 15 folds and the previous-lap-time baseline in 11 of 15. The previous-lap-time baseline recovered \(.032\) of the \(.056\) gap between the skill-conditioned policy and the no-skill baseline (57\%), leaving an additional \(.024\) weighted F1 associated with the multidimensional representation. Thus, a scalar performance proxy captures some learner-dependent variation but not all information provided by \(\mathbf{z}_s\).

The held-out predictions also reproduced the overall skill-dependent
composition of human coaching (Table~\ref{tab:coaching_effects}). We estimate
composition effects at two levels: between participants, relating each driver's
mean skill to their mean instruction mix, and within participants, relating
trial-level deviations in skill to deviations in composition. Human coaching
shifts from lateral-position guidance toward longitudinal control as skill
increases, most clearly within participants: \emph{move right} decreases by
$1.27$ percentage points, \emph{move left} by $0.79$, and \emph{throttle off}
increases by $1.14$ per 10 skill-percentile points. The held-out policy closely
tracks the complete human effect profile at both levels ($r=.98$ between and
$r=.97$ within), although not every category-specific effect is individually
reliable.
\paragraph{Instruction category: representational control.}
Fixed-context substitutions reveal that observational alignment and
representational control do not always coincide. Lateral guidance aligns across analyses: higher-skill donors reduce \emph{move right} by $0.93$ percentage points and \emph{move left} by $0.41$ per 10 skill-percentile points, consistent with the negative human and held-out policy relationships.

\emph{Throttle off} illustrates alignment without representational control. It shows strong human within-participant and held-out policy relationships
($+1.14$ and $+0.94$ percentage points), yet remains unchanged under
representation substitution ($+0.01$, n.s.). Its predicted skill dependence
therefore arises primarily from driving-context inputs that covary with skill, rather than from $\mathbf{z}_s$.

Conversely, the predicted share of \emph{throttle on/stay} increases under
substitution ($+1.70$, $p<.001$) despite exhibiting no reliable human or
held-out observational relationship. This effect should be interpreted
cautiously: because category probabilities are compositional, it may partly
reflect probability mass redistributed from the lateral-guidance categories as their predicted shares decrease. It nevertheless shows that changing
$\mathbf{z}_s$ alters the policy's category distribution, but not that this
particular change constitutes human-aligned adaptation.

Together, these results show why observational alignment and representational control must be evaluated separately. A policy can reproduce a human skill-dependent pattern through context without using the representation to produce it, while representation interventions can also expose sensitivities that lack corresponding evidence in human coaching.

\section{What Misalignment Costs}
\label{sec:human_study}

The offline evaluation establishes that the pretrained representation can influence the coaching policy's actions. We next examine the closed-loop consequences of this influence for the person being represented. In a 36-participant within-subject study, we compare coaching generated using a matched, a deliberately mismatched, and no skill representation. This design distinguishes the value of conditioning on an accurate representation from the cost of conditioning on an inaccurate one. We evaluate how these conditions affect participants' perceptions, compliance, and driving performance.

\subsection{Study Design and Procedure}

We recruited 36 participants (28 male, 8 female; ages 20--50) for an IRB-approved within-subject driving-simulator study.

Participants experienced three counterbalanced conditions: \textbf{Matched}, using their inferred skill representation; \textbf{Mismatched}, using the training-set embedding farthest (Euclidean) from their inferred representation; and \textbf{No skill}, using no learner-specific representation.
Matched and Mismatched used identical policy parameters and differed only in the representation supplied at inference, treating representation accuracy itself as the intervention.  No skill used a separately trained context-only policy with the same architecture minus the three skill pathways, differing from the other conditions in parameters as well as inputs. No-skill therefore does not isolate the effect of removing the embedding from an otherwise fixed policy, which we leave to future work. 

Participants drove in a static CARLA-based simulator using a physical cockpit with a steering wheel and pedals. The simulator used the same vehicle model and observation space as the simulator coaching dataset used to train the policy. Policy-generated verbal instructions were synthesized and delivered through a
headset.

Before the conditions, participants completed a questionnaire, two practice laps, and two uncoached laps to initialize their skill representation. Each condition comprised eight coached laps. After each lap, the frozen encoder updated the representation using the four most recent laps, or all available laps if fewer than four had been completed. In the Mismatched condition, we reselected the training-set embedding farthest from the updated representation in Euclidean distance for use on the next lap. After each block, participants completed a post-condition questionnaire and two uncoached laps that initialized the next block's skill estimate.
\subsection{Measures and Analysis}
All condition comparisons were paired within participant. We tested the planned directional contrasts Matched \(>\) Mismatched and Matched \(>\) No skill using one-sided Wilcoxon signed-rank tests, with Holm correction across the two contrasts within each outcome.
\paragraph{Perceived skill calibration.}
Our subjective outcome was a four-item, seven-point agreement scale measuring whether participants perceived the coaching as appropriate for their skill level. After reverse-coding the negatively worded item, responses were averaged, with higher scores indicating greater perceived skill calibration.

\paragraph{Behavioral compliance.}
We measure whether participants changed the relevant vehicle control in the instructed direction following instruction onset. Because the action may occur coincidentally, we estimate chance compliance by moving each instruction to 20 random times within the same lap and applying the same scoring rule. Above-chance compliance is \(C_{\mathrm{excess}}=C_{\mathrm{observed}}-C_{\mathrm{permuted}}\). 

\paragraph{Driving performance.}
We measure lap-time improvement from the mean of the two uncoached pre-condition baseline laps to the last  coached lap. Improvement is calculated as baseline minus coached lap time, so positive values indicate faster driving. 


\subsection{Study Results}

\begin{figure*}[t]
\centering
\includegraphics[
width=.75\textwidth,
keepaspectratio
]{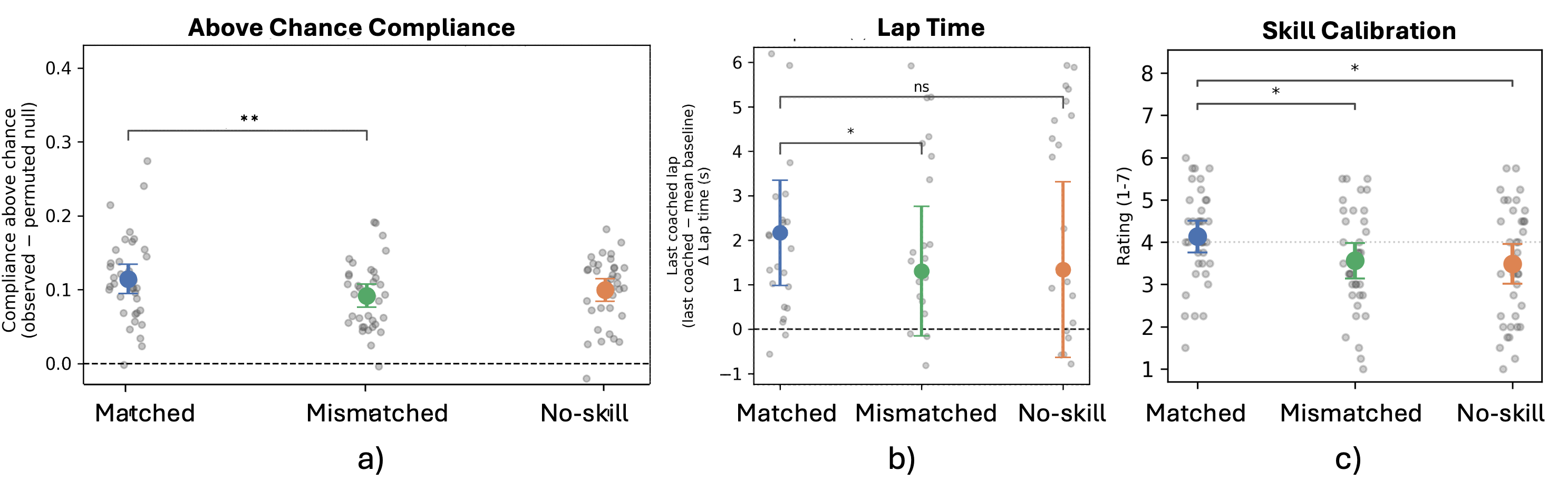}
\caption{
Effects of matched, mismatched, and no-skill conditioning.
\textbf{(a)} Above-chance compliance.
\textbf{(b)} Lap-time improvement from baseline to the last 
coached lap.
\textbf{(c)} Perceived skill calibration.
}
\label{fig:human_condition_results}
\end{figure*}

Figure~\ref{fig:human_condition_results} summarizes the three outcomes through which we evaluate the downstream consequences of representation alignment: behavioral response, driving improvement, and perceived skill calibration.

\paragraph{Alignment increased above-chance compliance relative to mismatch.}
Compliance exceeded the within-lap permutation baseline in all three conditions. Mean above-chance compliance was \(0.113\) under Matched coaching, \(0.088\) under Mismatched coaching, and \(0.100\) under No-skill coaching. Matched produced greater above-chance compliance than Mismatched (\(\Delta=.026\), one-sided \(p=.005\)) and directionally greater compliance than No skill (\(\Delta=.014\)), although the latter difference was not significant (\(p=.194\)).

\paragraph{Alignment increased  lap-time improvement relative to mismatch.}
Participants' last  coached lap was \(2.17\)~s faster than baseline under Matched coaching, \(1.31\)~s faster under Mismatched coaching, and \(1.34\)~s faster under No-skill coaching. Matched produced greater lap-time improvement than Mismatched (\(\Delta=.86\)~s, one-sided \(p=.024\)) and directionally greater improvement than No skill (\(\Delta = .83\)~s), although the latter difference was not reliable (\(p = .314\)).

\paragraph{Participants perceived whether the representation was aligned.}
Participants rated Matched coaching as better calibrated to their skill than both Mismatched coaching (\(M=4.13\) vs.\ \(3.56\); \(\Delta=.57\), one-sided \(p=.024\)) and No-skill coaching (\(M=4.13\) vs.\ \(3.49\); \(\Delta=.65\), \(p=.024\)). Mismatched and No-skill coaching received similar ratings. Unlike compliance and lap-time improvement, perceived calibration therefore distinguished coaching informed by an accurate representation from both an inaccurate representation and no representation.

Together, these results show that representation alignment propagated beyond the policy's internal decisions. Relative to an inaccurate representation, the matched representation increased compliance, improved end-of-block lap time, and produced coaching that participants perceived as better calibrated. Relative to no representation, matched coaching was also directionally better on all three outcomes, but only the difference in perceived calibration was statistically reliable.

\section{Discussion and Limitations}

Our results show that actionability of a pretrained human representation cannot be established by predictive accuracy alone. Predictive utility, observational alignment, and representational control captured different properties of the coaching policy. Some skill-dependent patterns were reproduced from driving context without being mediated by the representation, whereas embedding substitutions exposed sensitivities not evident in naturally occurring predictions. A policy can therefore appear appropriately personalized without using the representation to produce that adaptation, and can use a representation in ways not demonstrably aligned with human behavior. Evaluating pretrained human representations downstream requires both observational and interventional evidence.

The human study shows why this distinction matters. Relative to a deliberately mismatched representation, an aligned one improved compliance, end-of-block lap-time improvement, and perceived calibration, demonstrating that representational errors propagate through an agent's actions to the person receiving them. The No-skill comparison was more limited: only perceived calibration reliably favored Matched coaching. Conditioning on a representation is thus not uniformly better than immediate context alone; its value depends on its accuracy, suggesting agents should estimate representation uncertainty and reduce or withhold its influence when alignment is doubtful.

\paragraph{Limitations.} These findings are limited to one driving simulator, vehicle, coaching policy, and primary instructor. Our timing evaluation does not weight missed instructions by urgency. Moreover, the modifier stage was context-only, so the present representation-actionability analysis does not test whether skill changes the intensity of a recommended action. The deliberately distant Mismatched embeddings provide a clear intervention but may exceed naturally occurring estimation errors. The 36-participant study measured short-term responses over eight coached laps and
cannot establish retention or transfer, and the compliance window was selected from the observed data. Future work should test naturally occurring degrees of misalignment, preregister response measures, and evaluate whether these effects generalize across instructors, domains, and longer-term interaction.

\section{Conclusion}

Pretrained human representations become actionable when they influence an agent's decisions, but their value depends on whether that influence is aligned with the person receiving those decisions. Evaluating them therefore requires tracing representations through policy actions and into their consequences for people, not only measuring what the representations encode or predict.

\begin{ack}
This work was funded by Toyota Research Institute. The authors declare no other competing interests. 
\end{ack}

\bibliographystyle{plainnat}
\bibliography{references}
\end{document}